\documentclass[letterpaper]{article} 
\usepackage[preprint]{aaai2027}
\usepackage[hyphens]{url}  
\usepackage{graphicx} 
\usepackage{natbib}  
\usepackage{caption} 
\usepackage{booktabs}

\ifPDFTeX
\fi

\usepackage{amsmath}
\ifPDFTeX
  \usepackage{amssymb}
\else
  \usepackage{unicode-math}
\fi
\usepackage{etoolbox}   
\AtBeginEnvironment{equation}{\small}
\AtBeginEnvironment{align}{\small}
\AtBeginEnvironment{gather}{\small}
\AtBeginEnvironment{multline}{\small}
\usepackage{multirow}
\newcommand{\makecell}[1]{\begin{tabular}{@{}c@{}}#1\end{tabular}}
\usepackage{xcolor}
\usepackage{flushend}
\usepackage[hidelinks,bookmarks=false]{hyperref}
\definecolor{codelink}{HTML}{174C8C}
\newcommand{\gain}[1]{\,{\scriptsize\textcolor{green!50!black}{$\uparrow #1$}}}
\newcommand{\loss}[1]{\,{\scriptsize\textcolor{red!70!black}{$\downarrow #1$}}}
\newcommand{\same}{\,{\scriptsize\textcolor{gray!70!black}{$0.0$}}}

\title{Anchor-Segment Consolidation for Token-Efficient Omni-Model\\ Video Understanding}
\author{
    Han~Wang\textsuperscript{2}, Hao~Wu\textsuperscript{3},
    Yajie~Chai\textsuperscript{5}, Fan~Yang\textsuperscript{4,2},
    Yipu~Wang\textsuperscript{4,2}, Lifeng~Chen\textsuperscript{6},\\
    Yidong~Ma\textsuperscript{3}, Feng-Long~Xie\textsuperscript{3},
    Xu~Tang\textsuperscript{3}, Feilong~Chen\textsuperscript{3,4}\thanks{Corresponding authors.},
    Dongshuo~Yin\textsuperscript{1}\footnotemark[1]
}
\affiliations{
    \textsuperscript{1}University of Science and Technology of China\quad
    \textsuperscript{2}University of Chinese Academy of Sciences\\
    \textsuperscript{3}Xiaohongshu Inc.\quad
    \textsuperscript{4}Institute of Automation, Chinese Academy of Sciences\\
    \textsuperscript{5}Baidu, Inc.\quad
    \textsuperscript{6}University of Georgia\\[.25em]
    \textbf{Code} \enspace
    \href{https://github.com/HorizonWg/ASC-Token-Compress}{\textcolor{codelink}{\nolinkurl{https://github.com/HorizonWg/ASC-Token-Compress}}}
}

\begin{document}

\maketitle
\begin{abstract}
Video content is highly redundant over time, yet existing Omni models encode frames uniformly, causing visual and audio token sequences to grow linearly with video length.
This burdens the language-model context window and, in long-video inference, incurs substantial ViT latency that can even exceed LLM latency, a cost that post-encoding token compression cannot reduce.
Inspired by the neurobiological mechanism of event segmentation in the human brain, we propose \textbf{Anchor-Segment Consolidation (ASC)}, a multimodal token compression framework built on anchor identification, structured segmentation, and within-segment consolidation.
For video, we instantiate ASC as \textbf{ASC-ViT}, which moves patch-level pruning before the ViT forward pass: non-anchor frames are pruned by our proposed Integrate-and-Trigger Pruning (ITP), and their retained tokens share segment-wide bidirectional attention with fully preserved anchors to access global context.
The resulting ViT is trained separately through distillation.
For audio, ASC retains salient tokens as anchors and consolidates the remaining tokens within each audio segment.
We further introduce Cross-Modal Anchor Binding, which injects audio saliency into visual anchor detection so that audio and visual cues jointly determine segment boundaries.
The resulting acceleration pipeline is streamlined and compatible with standard inference acceleration frameworks.
Experiments on five audio-visual understanding benchmarks show that ASC reduces ViT latency by 55\% and achieves a 2.17$\times$ speedup without degrading average performance.
\end{abstract}


\section{Introduction}
\label{sec:intro}

Video understanding requires reasoning jointly over visual content and accompanying audio, making Omni models a natural foundation for long-form video intelligence.
However, video content is highly redundant over time: adjacent frames often differ only locally, and long stretches may depict the same scene, action, or speaker.
As video duration increases, both visual and audio tokens grow substantially, making compression necessary for both modalities.
Yet existing Omni models typically encode frames and audio segments uniformly, causing token sequences to scale linearly with video length, burdening the language-model context window and increasing inference cost.
More importantly, in long-video inference, the ViT encoder can become a dominant latency source, sometimes even exceeding the downstream LLM.
Post-encoding token compression can shorten the sequence consumed by the LLM, but cannot recover the ViT computation already spent to produce those tokens.

This limitation is shared by recent token compression methods more broadly.
Most methods act after dense embeddings or tokens have been produced, using similarity-based merging, attention-guided dropping, or language-model-side pruning.
They reduce what the LLM processes, but leave encoder-side computation untouched.
Even earlier interventions usually operate at the frame level or modify attention computation itself, rather than enabling patch-level pruning before ViT encoding while preserving global context.
Some approaches further introduce custom attention operations, kernels, or dynamic sequence layouts, complicating deployment with standard accelerators such as FlashAttention~\cite{dao2022flashattention,dao2023flashattention2}.
Another limitation is that existing methods rarely model the imperfect coupling between audio and vision: acoustic and visual changes may coincide, diverge, or occur independently, so isolated compression rules can yield inconsistent boundaries or miss events salient in only one modality.
This leaves two gaps unaddressed by prior work: (i) an architecture-level mechanism that prunes video tokens before ViT encoding, preserves the global semantics normally provided by full-context attention, and remains compatible with existing inference stacks; and (ii) a unified segmentation principle that lets either audio or visual saliency trigger coherent content boundaries while respecting modality-specific redundancy.

We draw inspiration from the neurobiological mechanism of event segmentation in the human brain.
Human perception identifies salient transitions as event boundaries, groups intervening content into coherent segments, and consolidates redundant details while preserving event structure~\cite{zacks2007event,kurby2008segmentation,squire2015memory}.
Motivated by this principle, we propose Anchor-Segment Consolidation (ASC), a multimodal token compression framework organized around anchor identification, structured segmentation, and within-segment consolidation.
ASC couples audio and vision when determining video segment boundaries, while allowing each modality to consolidate tokens according to its own efficiency bottleneck.
Fig.~\ref{fig:first} provides an overview of ASC's motivation and design.

For video, we instantiate ASC as ASC-ViT, which moves patch-level pruning before the ViT forward pass.
Anchor frames are fully preserved, while non-anchor frames are pruned by our proposed Integrate-and-Trigger Pruning (ITP), which selects informative patches based on accumulated temporal change.
To preserve global context, retained tokens from non-anchor frames share segment-wide bidirectional attention with fully preserved anchors, allowing them to access the contextual representation of the whole segment.
The resulting ViT is trained separately through distillation.
Because pruning occurs at the encoder input, ASC-ViT directly reduces ViT computation while leaving internal attention computation unchanged.

For audio, ASC adopts a lightweight consolidation strategy: salient audio tokens are retained as anchors, and the remaining tokens are consolidated within each segment without additional trainable modules.
To couple the two modalities, we introduce Cross-Modal Anchor Binding, which injects audio saliency into visual anchor detection so that audio and visual cues jointly determine video segment boundaries.
Thus, a salient auditory event can trigger a new segment even when the visual stream changes little, avoiding two independent compression pipelines.

Our contributions are as follows:
\begin{itemize}
    \item We propose Anchor-Segment Consolidation (ASC), a unified framework that compresses multimodal tokens through anchor identification, structured segmentation, and within-segment consolidation.
    \item We propose ASC-ViT, combining pre-ViT Integrate-and-Trigger Pruning (ITP), segment-wide bidirectional attention, and distillation training to reduce ViT computation while preserving global context.
    \item We introduce lightweight audio consolidation and Cross-Modal Anchor Binding, enabling audio and visual saliency to jointly determine video segment boundaries.
    \item Experiments on five benchmarks show that ASC reduces ViT latency by 55\% and achieves a 2.17$\times$ speedup without degrading average performance.
\end{itemize}

\section{Related Work}
\label{sec:related}

\subsection{Visual Token Compression}
\label{sec:related-visual}

A broad line of work seeks to reduce visual tokens by exploiting the temporal redundancy of video~\cite{lin2024videollava,xu2024pllava,zhang2024longva}.
Methods such as EVS~\cite{bagrov2025evs} and FastV~\cite{chen2024fastv} reduce redundant visual tokens after dense visual representations have been produced, while ToMe~\cite{bolya2023tome} and LLaVA-PruMerge~\cite{shang2024prumerge} perform progressive or similarity-based token merging, and vid-TLDR~\cite{choi2024vidtldr} extends training-free token merging to video transformers; VoCo-LLaMA~\cite{ye2024vocollama} instead compresses vision tokens on the language-model side.
More recent efforts move closer to the input or encoder side: LLaVA-OneVision-2~\cite{an2026llavaov2} introduces a codec-stream tokenization paradigm that allocates visual evidence before encoding using bit-cost, motion, and residual cues from compressed video streams, and EarlyTom~\cite{wang2026earlytom} performs training-free frame-level merging inside selected ViT layers.
Despite this progress, RGB-based patch-level pruning before a standard ViT forward pass remains underexplored, especially when the pruned frames still need access to segment-level global context without modifying accelerator-friendly attention computation.
Visual primitives have also been studied for grounded multimodal reasoning~\cite{yang2026genesis} and parallel spatial decoding~\cite{yang2026genesispi}.
Fine-grained vision-language models also support pixel-level segmentation and editing~\cite{yang2026seg,yang2025focus} and trajectory-guided spatial understanding~\cite{yang2026tracevision}.

\subsection{Omni Token Compression}
\label{sec:related-omni}

A growing line of work studies token compression for omni-modal LLMs that jointly consume video and audio.
X-LLM compresses frame-level speech features into token-level embeddings~\cite{chen2023xllm}.
OmniZip~\cite{tao2025omnizip} uses audio-derived retention scores to adapt video pruning over time, while OmniSIFT~\cite{ding2026omnisift} uses visual cues to guide audio token selection through cross-attention.
OmniRefine~\cite{deng2026omnirefine} further explores correspondence-aware audio-visual chunk alignment before cooperative compression, and OmniDrop~\cite{park2026omnidrop} performs query-guided progressive pruning inside the LLM decoder.
O-MARC~\cite{wu2026omarc} introduces memory-augmented compression with rollout-based optimization.
Together, these methods show that audio-visual redundancy can be exploited beyond vision-only compression.
However, their cross-modal coupling is typically formulated as guidance, alignment, or decoder-side selection over already formed modality streams, rather than as a boundary-detection mechanism in which either audio or visual saliency can trigger a new video segment.

\section{Method}
\label{sec:method}

\begin{figure*}[t]
\centering
\includegraphics[width=\textwidth]{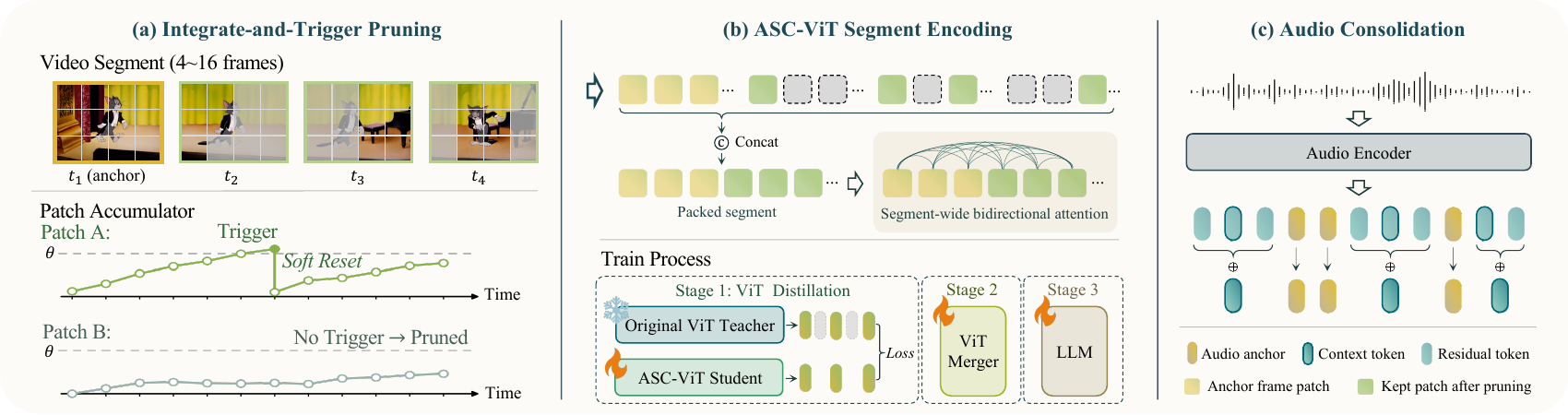}
\hfil
\caption{Overview of ASC's visual and audio compression.
(a) Anchor frames are fully retained, while each non-anchor patch accumulates temporal changes and is kept only upon reaching the threshold; otherwise, it is pruned.
(b) The retained patches are packed by segment and encoded with segment-wide bidirectional attention. ASC-ViT is first distilled from the original ViT, followed by lightweight adaptation of the merger and LLM.
(c) Audio anchors are preserved, while residual tokens are consolidated into nearby context tokens within anchor-bounded intervals.
}
\label{fig:main}
\end{figure*}
ASC follows three stages: anchor identification, structured segmentation, and within-segment consolidation (Fig.~\ref{fig:main}).
Audio and visual cues jointly determine video segment boundaries, after which ASC-ViT prunes and jointly encodes visual segments, while audio tokens are consolidated around independently selected anchors.
Throughout, a video is encoded as $T$ temporal chunks over a merged spatial grid of size $H\!\times\!W$ under a spatial merge factor $s$, giving $N\!=\!T\,H\,W$ visual tokens indexed by frame $t$ and spatial position $p$; the paired audio stream provides $A$ $D$-dimensional tokens indexed by $j$.

\subsection{Anchoring Events Across Modalities}
\label{sec:method:anchor}

ASC combines auditory and visual changes to determine video segment boundaries, while audio consolidation independently selects token-level anchors.

\paragraph{Visual content signal.}
For each spatial position we measure how much its appearance changes between consecutive frames.
Following the adaptive content-based change detection of PySceneDetect~\cite{castellano2018pyscenedetect,lienhart1999shot}, we compute a per-frame visual change score $c_t$ as the mean over spatial positions of the RGB $\ell_1$ difference between frames $t\!-\!1$ and $t$, so that $c_t$ is large exactly at visual scene transitions and small over static stretches.
This is a purely pixel-level statistic computed once before any encoding.
Shot-based segmentation and frame deduplication have also been used to prepare video training data~\cite{chen2025mindvl}.

\paragraph{Audio saliency signal.}
Auditory importance is derived from the audio encoder~\cite{radford2023whisper} itself rather than from a separately trained scorer: for token $j$ we define $\phi_j$ as its received-attention mass in the encoder's final self-attention layer, i.e.\ how strongly the rest of the sequence attends to it and thus how much information it carries.
We obtain $\phi_j$ with a single lightweight query--key pass over the last layer, computed per attention chunk and averaged over heads and queries.
This pass is a read-only side computation that leaves the encoder's own forward unchanged, so the encoder continues to run under fused kernels such as FlashAttention~\cite{dao2022flashattention,dao2023flashattention2}; it adds no parameters and only a small, chunk-local overhead that scales with the per-chunk sequence length rather than the full audio length.
To make this comparable to the visual timeline, we pool the token-level importance onto the video's chunk axis by proportional time alignment.
Chunk $t$ owns the audio span $\Omega_t\!=\![\,(t\!-\!1)A/T,\ tA/T\,)$, and its saliency is the peak importance in that span,

\begin{equation}
\label{eq:audio_pool}
\psi_t \;=\; \max_{\,j \in \Omega_t}\ \phi_j ,
\end{equation}
so that a transient acoustic onset registers as a peak rather than being averaged away.

\paragraph{Cross-modal anchor binding.}
ASC fuses audio saliency with visual change so that either modality can trigger a video segment boundary.
The audio signal is normalized and rescaled before being added to the visual signal,

\begin{equation}
\label{eq:fuse}
\tilde{s}_t \;=\; c_t \;+\; w \cdot \frac{\psi_t}{\max_{t'}\psi_{t'}}
\cdot v_{\text{scale}} ,
\end{equation}
where $w$ controls the audio contribution and $v_{\text{scale}}\!=\!\max(c_{\min},Q_{0.9}(c))$ maps normalized audio saliency into the visual range.
Here, $c_{\min}$ is the minimum visual change required for a boundary and $Q_{0.9}(c)$ is the $90$th percentile of the visual signal.
This scaling allows a strong audio onset to cross the boundary floor during visually static intervals while preserving dominant visual cuts.
Setting $w\!=\!0$ recovers video-only detection.

\paragraph{Adaptive anchor selection.}
Anchors are the chunks that begin a new segment.
A chunk is selected when its fused score both spikes relative to its local temporal neighborhood and exceeds the absolute floor $c_{\min}$, following the adaptive-ratio criterion of PySceneDetect.
We constrain each segment to $4$--$16$ frames, suppressing over-dense detections and uniformly splitting over-long stretches.
The upper bound prevents the quadratic self-attention cost of segment-level sequences from offsetting the computation saved by patch pruning.
A budget cap limits the total number of anchors, dropping the least salient optional anchors first while retaining the length-enforcing ones.
The selected anchors form the set $\mathcal{A}\!\subseteq\!\{1,\dots,T\}$, which partitions the timeline into consecutive segments $\mathcal{S}_k\!=\![\tau_k,\tau_{k+1})$ with $\tau_k\!\in\!\mathcal{A}$.
This partition governs the visual consolidation of Sec.~\ref{sec:method:ascvit}.

\subsection{ASC-ViT: Pruning Before Encoding}
\label{sec:method:ascvit}

Given the video segments, ASC-ViT prunes non-anchor patches before encoding and jointly encodes the surviving patches within each segment.
Anchor frames remain complete, while segment-wide attention enables all retained patches to interact, directly reducing ViT computation while preserving cross-frame context.

\paragraph{Integrate-and-trigger pruning.}
Non-anchor frames are pruned by Integrate-and-Trigger Pruning (ITP), an event-driven criterion reminiscent of the integrate-and-fire dynamics of spiking neurons~\cite{gerstner2002spiking,tavanaei2019snn}.
Continuous integrate-and-fire has also been used for speech feature aggregation in multimodal recognition~\cite{ni2024vilas}.
Each spatial position integrates local temporal change and triggers retention only when the accumulated evidence crosses a threshold.
Specifically, $\delta_p^t$ is the summed RGB $\ell_1$ difference within spatial merge unit $p$ between frames $t-1$ and $t$, spatially debiased and clamped at zero to suppress global illumination changes.
The decayed accumulator and keep mask are defined as

\begin{equation}
\label{eq:emafire}
\begin{aligned}
a_p^t
&= \mathbf{1}_{t \notin \mathcal{A}}
\big(\alpha a_p^{t-1} + \delta_p^t\big), \\
m_p^t
&= \mathbf{1}_{t \in \mathcal{A}}
+ \mathbf{1}_{t \notin \mathcal{A}}
\mathbf{1}\!\left[a_p^t \ge \theta\right].
\end{aligned}
\end{equation}
Thus anchor frames are always fully retained and also hard-reset the accumulators, making each anchor a true segment boundary.
When a non-anchor position fires, its patch is kept and the accumulator is \emph{soft-reset} by $a_p^t \!\leftarrow\! a_p^t - \theta$, so residual evidence carries forward rather than being discarded.
Fast-changing regions therefore fire often and keep their salient patches, whereas static regions rarely fire and are pruned aggressively.
The threshold $\theta$ is found by binary search so that the retained-token fraction matches a target keep ratio $\rho$, allowing ASC to operate at prescribed compression budgets.

\paragraph{Position-preserving assembly.}
The kept patches of a segment---all patches of its anchor frame plus the fired patches of its non-anchor frames---are concatenated into a single sparse sequence.
Each surviving patch keeps the positional encoding it would have had in the full grid: positions are computed from the original unpruned layout and then gathered at the kept indices, so the encoder's rotary position scheme~\cite{su2021roformer} is used unmodified.
To supply the temporal information lost when non-anchor frames become sparse, we add a small set of learnable frame embeddings $\{\mathbf{e}_r\}$: a patch at relative frame index $r(p)$ within its segment receives $\mathbf{h}_p \!\leftarrow\! \mathbf{h}_p + \mathbf{e}_{r(p)}$ after patch embedding.
These embeddings are the only parameters ASC-ViT adds.

\paragraph{Segment-wide attention.}
ASC-ViT widens attention from individual frames to all surviving patches within each anchor segment.
A patch $p$ attends over the retained patches in its segment $\mathcal{S}_{k(p)}$,

\begin{equation}
\label{eq:segattn}
\hat{\mathbf{z}}_p \;=\; \mathrm{Attn}\!\Big(\mathbf{q}_p,\;
\{\mathbf{k}_{p'},\mathbf{v}_{p'}\}_{\,p' \in \mathcal{S}_{k(p)}}\Big).
\end{equation}
Jointly modeling the complete anchor frame and sparse non-anchor frames enables retained patches to exchange the cross-frame context removed by pruning.
The attention operator remains unchanged; ASC-ViT only packs surviving tokens into segment-level attention groups, retaining compatibility with fused kernels such as FlashAttention~\cite{dao2022flashattention,dao2023flashattention2}.

\paragraph{Distillation.}
ASC-ViT is trained to reproduce the representation a full-frame encoder would have produced~\cite{hinton2015distilling}.
A frozen teacher $f_{\text{tch}}$ encodes every frame densely, while the student $f_{\text{stu}}$ encodes the pruned segment sequence.
The objective aligns the two only at the positions the student actually keeps, so the teacher is never asked to supervise tokens that ASC-ViT discards.
For compactness, we flatten the spatiotemporal keep mask $m_p^t$ into $m_p$ in the loss below.
The loss combines Smooth L1~\cite{girshick2015fastrcnn} with cosine distance:

\begin{equation}
\label{eq:distill}
\mathcal{L}_{\text{distill}} \;=\;
\sum_{p:\,m_p=1}
\Big[\,\mathrm{SmoothL1}\big(\hat{\mathbf{z}}_p,\mathbf{z}_p\big)
\;+\; \lambda\big(1-\cos(\hat{\mathbf{z}}_p,\mathbf{z}_p)\big)\Big],
\end{equation}
where $\mathbf{z}_p$ and $\hat{\mathbf{z}}_p$ are the teacher and student outputs at kept position $p$ and $\lambda$ balances the two terms.
The alignment is applied both before and after the token merger, so that ASC-ViT matches the teacher at the patch level and after merging.
For Qwen3-Omni, which exposes intermediate DeepStack features to the language model, we additionally align the corresponding DeepStack-layer features between the student and teacher.
Only the ViT and its frame embeddings are updated; all other parameters stay frozen.
To ease optimization under aggressive pruning, training follows a curriculum~\cite{bengio2009curriculum} that progressively lengthens the segments seen by the student.

\subsection{Audio Consolidation}
\label{sec:method:audio}

In our instantiation, audio consolidation targets downstream token redundancy rather than encoder-side computation.
ASC therefore handles audio economically and without added parameters, reusing the same importance signal $\phi_j$ introduced in Sec.~\ref{sec:method:anchor} for both cross-modal anchor binding and audio consolidation, so no additional scorer or forward pass is required beyond the lightweight last-layer query--key computation described there.

\begin{table*}[t]
\centering
\small
\setlength{\tabcolsep}{4pt}
\begin{tabular}{l cc ccccc cc}
\toprule
\multirow[c]{2}{*}[-1.4ex]{Method} & \multicolumn{2}{c}{Settings}
 & \multicolumn{5}{c}{Benchmark} & \multirow[c]{2}{*}[-1.4ex]{Avg.} & \multirow{2}{*}[-0.4ex]{\makecell{Total TTFT\\(ms){\scriptsize$\downarrow$}}} \\
\cmidrule(lr){2-3}\cmidrule(lr){4-8}
 & \makecell{Vision\\Keep} & \makecell{Audio\\Keep}
 & VideoMME & VideoMME\,v2 & DailyOmni & WorldSense & OmniVideoBench & & \\
\midrule
\multicolumn{10}{c}{\textit{Qwen2.5-Omni-7B}} \\
\midrule
Full Tokens    & $100\%$ & $100\%$ & 70.6 & 32.2 & 63.5 & 51.0 & 39.2 & 51.3 & 2561\,{\scriptsize$(1.00\times)$} \\
FastV          & $50\%$ & $100\%$  & \underline{70.1}\loss{0.5} & \textbf{32.2}\same & 62.9\loss{0.6} & \textbf{51.0}\same & 39.6\gain{0.4} & \underline{51.2}\loss{0.1} & 1946\,{\scriptsize$(1.32\times)$} \\
DyCoke         & $50\%$ & $50\%$   & 69.9\loss{0.7} & 31.5\loss{0.7} & 62.7\loss{0.8} & 49.3\loss{1.7} & \underline{39.7}\gain{0.5} & 50.6\loss{0.7} & \underline{1665}\,{\scriptsize$(1.54\times)$} \\
OmniZip        & $50\%$ & $50\%$   & 69.3\loss{1.3} & \underline{31.8}\loss{0.4} & 63.1\loss{0.4} & 49.7\loss{1.3} & 38.3\loss{0.9} & 50.4\loss{0.9} & 1706\,{\scriptsize$(1.50\times)$} \\
OmniSIFT*      & $50\%$ & $50\%$   & 67.9\loss{2.7} & 28.5\loss{3.7} & \textbf{69.9}\gain{6.4} & 49.0\loss{2.0} & 35.6\loss{3.6} & 50.2\loss{1.1} & 1701\,{\scriptsize$(1.51\times)$} \\
\textbf{ASC}   & $50\%$  & $50\%$  & \textbf{70.6}\same & \textbf{32.2}\same & \underline{65.8}\gain{2.3} & \underline{50.1}\loss{0.9} & \textbf{39.8}\gain{0.6} & \textbf{51.7}\gain{0.4} & \textbf{1182}\,{\scriptsize$\mathbf{(2.17\times)}$} \\
\midrule
\multicolumn{10}{c}{\textit{Qwen3-Omni-30B-A3B}} \\
\midrule
Full Tokens    & $100\%$ & $100\%$ & 75.7 & 35.2 & 73.4 & 53.9 & 43.5 & 56.3 & 1650\,{\scriptsize$(1.00\times)$} \\
FastV          & $50\%$ & $100\%$  & \underline{75.5}\loss{0.2} & \underline{35.1}\loss{0.1} & \underline{73.4}\same & \textbf{54.1}\gain{0.2} & \underline{43.5}\same & \underline{56.3}\same & 1028\,{\scriptsize$(1.61\times)$} \\
DyCoke         & $50\%$ & $50\%$   & \textbf{75.8}\gain{0.1} & 34.9\loss{0.3} & 71.5\loss{1.9} & 52.6\loss{1.3} & 42.9\loss{0.6} & 55.5\loss{0.8} & \underline{910}\,{\scriptsize$(1.81\times)$} \\
OmniZip        & $50\%$ & $50\%$   & 75.4\loss{0.3} & \textbf{35.3}\gain{0.1} & 73.3\loss{0.1} & \underline{54.0}\gain{0.1} & 43.4\loss{0.1} & \underline{56.3}\same & 925\,{\scriptsize$(1.78\times)$} \\
\textbf{ASC}   & $50\%$  & $50\%$  & \textbf{75.8}\gain{0.1} & 35.0\loss{0.2} & \textbf{73.5}\gain{0.1} & \underline{54.0}\gain{0.1} & \textbf{43.6}\gain{0.1} & \textbf{56.4}\gain{0.1} & \textbf{750}\,{\scriptsize$\mathbf{(2.20\times)}$} \\
\bottomrule
\end{tabular}
\caption{Main results on five audio-visual benchmarks with GPU-only Total TTFT. Small colored values denote changes from Full Tokens, while \textbf{bold} and \underline{underlined} values mark the best and second-best compressed methods. All methods use matched training data and settings except *OmniSIFT, which uses official weights because its training data are unavailable.}
\label{tab:main}
\end{table*}

\paragraph{Importance anchors.}
The most important tokens by $\phi_j$ are retained verbatim as audio anchors $\mathcal{B}\!\subseteq\!\{1,\dots,A\}$.
Independently of the visual anchor frames, these audio tokens are retained verbatim and act as hard boundaries for audio merging, so consolidation never crosses a salient audio event.
The anchors split the audio timeline into intervals; within each interval a number of context hosts is allocated in proportion to the interval length, and the highest-importance tokens are chosen as those hosts.

\paragraph{Adjacency-bounded residual merge.}
Every remaining non-host token is assigned to its nearest host in time, forming contiguous cells $\mathcal{C}_h$ that never span an anchor.
Let $\mathcal{C}_h^{(G)}\!\subseteq\!\mathcal{C}_h$ contain at most the $G$ cell members with the highest cosine similarity to host $h$.
Each host then absorbs this selected subset through a similarity-weighted residual update,

\begin{equation}
\label{eq:audiomerge}
\hat{\mathbf{x}}_h \;=\;
\frac{\mathbf{x}_h + \sum_{i \in \mathcal{C}_h^{(G)}} \omega_i\, \mathbf{x}_i}
     {1 + \sum_{i \in \mathcal{C}_h^{(G)}} \omega_i} ,
\end{equation}
where $\omega_i\!=\!\mathrm{softmax}_{\,i \in \mathcal{C}_h^{(G)}}(\cos(\mathbf{x}_i,\mathbf{x}_h))$.
Because these weights sum to one, the original host contributes exactly half of the updated representation whenever its selected subset is nonempty; unselected cell members are dropped.
The operation is training-free: audio embeddings are detached before merging, so no gradient flows through the audio compression.

\subsection{Uptraining for Distribution Adaptation}
\label{sec:method:uptrain}

Compression changes the number, arrangement, and distribution of tokens received by the downstream model.
A brief uptraining stage adapts the model to this compressed regime; its purpose is adaptation rather than capability gain, and both steps use limited data and optimization.

\paragraph{Merger adaptation.}
With the ViT, audio encoder, and language model frozen, only the token merger is tuned on LLaVA-Video-178K~\cite{zhang2024llavavideo} so that it maps ASC-ViT's outputs into the representation the language model expects.
This step is necessary because distillation aligns the pruned ViT with the dense teacher but cannot make the resulting token distribution exactly identical to the original ViT output.

\paragraph{Language-model adaptation.}
The language model is then briefly tuned for $400$ steps, with all encoders and the merger frozen, on LongVALE~\cite{geng2025longvale} and OmniVideo-100K~\cite{cai2026omnivideo100k}.
LongVALE provides explicit supervision for learning audio-visual temporal alignment under the compressed token organization.
OmniVideo-100K provides broad audio-visual reasoning data constructed from structured scripts and evidence chains, and is used as a general audio-visual understanding corpus.
For fairness, the uncompressed baseline is uptrained on the same data with the same schedule, so measured differences reflect compression rather than additional fine-tuning.

\section{Experiments}
\label{sec:exp}

\providecommand{\gain}[1]{\,{\scriptsize\textcolor{green!50!black}{$\uparrow #1$}}}
\providecommand{\loss}[1]{\,{\scriptsize\textcolor{red!70!black}{$\downarrow #1$}}}
\providecommand{\same}{\,{\scriptsize\textcolor{gray!70!black}{$0.0$}}}

\subsection{Experimental Setup}
\label{sec:exp:setup}

\paragraph{Models and evaluation.}
We evaluate ASC on Qwen2.5-Omni-7B~\cite{xu2025qwen25omni} and Qwen3-Omni-30B-A3B~\cite{xu2025qwen3omni}, covering both dense and mixture-of-experts backbones.
Evaluation is conducted on VideoMME~\cite{fu2024videomme}, VideoMME v2~\cite{fu2026videommev2}, DailyOmni~\cite{zhou2025dailyomni}, WorldSense~\cite{hong2025worldsense}, and OmniVideoBench~\cite{li2025omnivideobench}.
For accuracy evaluation, videos are sampled at 2 FPS and capped at 256 frames, with each sampled frame limited to at most 320 visual tokens.
We report each benchmark's official metric together with the arithmetic mean across all five benchmarks.

\paragraph{Baselines and efficiency.}
We compare ASC with FastV, DyCoke~\cite{tao2024dycoke}, OmniZip, and OmniSIFT.
At the default operating point, DyCoke, OmniZip, OmniSIFT, and ASC use matched $50\%$ visual and $50\%$ audio keep ratios, whereas FastV compresses vision only.
ASC's ViT and merger adaptation are intended to accommodate compression rather than enhance model capability.
The former distills the original encoder, and the latter updates only a small parameter set to align compressed tokens.
Full Tokens and all reproducible baselines use the same LLM SFT data and schedule as ASC.
Efficiency is measured on a single NVIDIA H200 141GB under identical configurations.
Time to first token (TTFT) is reported under two scopes.
Total TTFT covers GPU-only model execution from prepared inputs, whereas E2E TTFT covers wall-clock latency from raw input, including preprocessing, CPU computation, host-to-device transfer, and GPU inference.
ViT TTFT separately isolates vision-encoder execution.
We report Total TTFT for both backbones, with peak GPU memory, total TFLOPs, ViT TTFT, and E2E TTFT additionally reported on Qwen2.5-Omni-7B.
All speedups are computed relative to Full Tokens under the same setting.

\subsection{Main Results}
\label{sec:exp:main}

Table~\ref{tab:main} compares ASC with token compression baselines on two Omni-model backbones.
On Qwen2.5-Omni-7B, ASC improves the average score from $51.3$ to $51.7$ while using only $50\%$ visual tokens and $50\%$ audio tokens.
The gain is most visible on DailyOmni, where the complete ASC pipeline after lightweight adaptation improves over the equally adapted Full Tokens baseline by $2.3$ points; the effect of LLM adaptation is analyzed separately in Table~\ref{tab:uptrain}.
ASC also improves OmniVideoBench by $0.6$ points and matches Full Tokens on VideoMME and VideoMME v2.
The only notable drop is on WorldSense, where ASC is $0.9$ points below Full Tokens, indicating that some real-world perception cases may still benefit from denser visual evidence.

Compared with baselines, ASC provides the best average score among compressed methods on Qwen2.5-Omni-7B.
FastV preserves the average score well but compresses only visual tokens, leaving audio sequence length unchanged.
DyCoke, OmniZip, and OmniSIFT compress both modalities but lose $0.7$, $0.9$, and $1.1$ average points respectively under the same backbone.
ASC instead obtains a positive average change, indicating that its event-aware anchor-segment structure is less destructive than independently pruning or selecting already formed modality streams.

The same trend holds on Qwen3-Omni-30B-A3B.
ASC achieves an average score of $56.4$, slightly above the $56.3$ Full Tokens baseline, while maintaining the same $50\%$ visual and audio keep ratios.
FastV and OmniZip approximately preserve the average score on this stronger backbone, but ASC is the only compressed method that improves all reported benchmark columns except VideoMME v2.
These results suggest that ASC is not tied to a single model scale and can be applied to both compact and stronger Omni backbones.

\begin{table}[t]
\centering
\small
\setlength{\tabcolsep}{3pt}
\begin{tabular}{l cc c c}
\toprule
Method & \makecell{Peak\\Memory\,{\scriptsize$\downarrow$}} & \makecell{Total\\TFLOPs\,{\scriptsize$\downarrow$}}
 & \makecell{ViT\\TTFT (ms)\,{\scriptsize$\downarrow$}} & \makecell{E2E\\TTFT (ms)\,{\scriptsize$\downarrow$}} \\
\midrule
Full Tokens   & 28.9 GB & 1638 & 939\,{\scriptsize$(1.00\times)$} & 3247\,{\scriptsize$(1.00\times)$} \\
DyCoke        & 22.8 GB & 697  & 939\,{\scriptsize$(1.00\times)$} & 2332\,{\scriptsize$(1.39\times)$} \\
OmniZip       & 22.8 GB & 695  & 939\,{\scriptsize$(1.00\times)$} & 2375\,{\scriptsize$(1.37\times)$} \\
OmniSIFT      & 22.9 GB & 705  & 939\,{\scriptsize$(1.00\times)$} & 2366\,{\scriptsize$(1.37\times)$} \\
\textbf{ASC}  & \textbf{22.1 GB} & \textbf{572}  & \textbf{423}\,{\scriptsize$\mathbf{(2.22\times)}$} & \textbf{1868}\,{\scriptsize$\mathbf{(1.74\times)}$} \\
\bottomrule
\end{tabular}
\caption{Detailed efficiency on Qwen2.5-Omni-7B. ViT TTFT isolates vision-encoder latency, while E2E TTFT measures the complete wall-clock time to the first generated token, including input processing and CPU-side computation. Speedups are computed relative to Full Tokens.}
\label{tab:efficiency}
\end{table}

\subsection{Efficiency Analysis}
\label{sec:exp:efficiency}

Table~\ref{tab:main} shows that ASC reduces GPU-only Total TTFT from $2561$ ms to $1182$ ms on Qwen2.5-Omni and from $1650$ ms to $750$ ms on Qwen3-Omni, yielding $2.17\times$ and $2.20\times$ speedups, respectively.
Table~\ref{tab:efficiency} further reports the detailed Qwen2.5-Omni efficiency breakdown.
Post-encoding baselines leave ViT TTFT unchanged at $939$ ms and achieve only $1.37$--$1.39\times$ E2E speedups.
ASC reduces ViT TTFT to $423$ ms and E2E TTFT from $3247$ ms to $1868$ ms, corresponding to $2.22\times$ and $1.74\times$ speedups.
The substantial E2E gain shows that ASC introduces no additional CPU-side bottleneck and that its GPU-side savings carry over to the complete inference pipeline.
Total TFLOPs of ASC fall from $1638$ to $572$ and peak memory from $28.9$ to $22.1$ GB.

Segment-wide attention increases the attention-matmul cost from $\mathcal{O}(Ln^2)$ to $\mathcal{O}((\rho Ln)^2)$, a relative factor of $\rho^2L$.
However, with $L\!\leq\!16$, token-linear projections and MLPs remain the dominant ViT cost and decrease with $\rho$, while Qwen2.5-Omni's mostly windowed attention further limits the quadratic overhead.
The measured speedup therefore comes jointly from reduced arithmetic, lower memory traffic, and fewer kernel launches and scheduling operations after segment-level packing.
Even with full attention in every ViT layer, ASC achieves a $1.52\times$ reduction in ViT FLOPs and a $1.82\times$ ViT latency speedup on Qwen3-Omni.

\begin{figure}[t]
\centering
\includegraphics[width=3.2in]{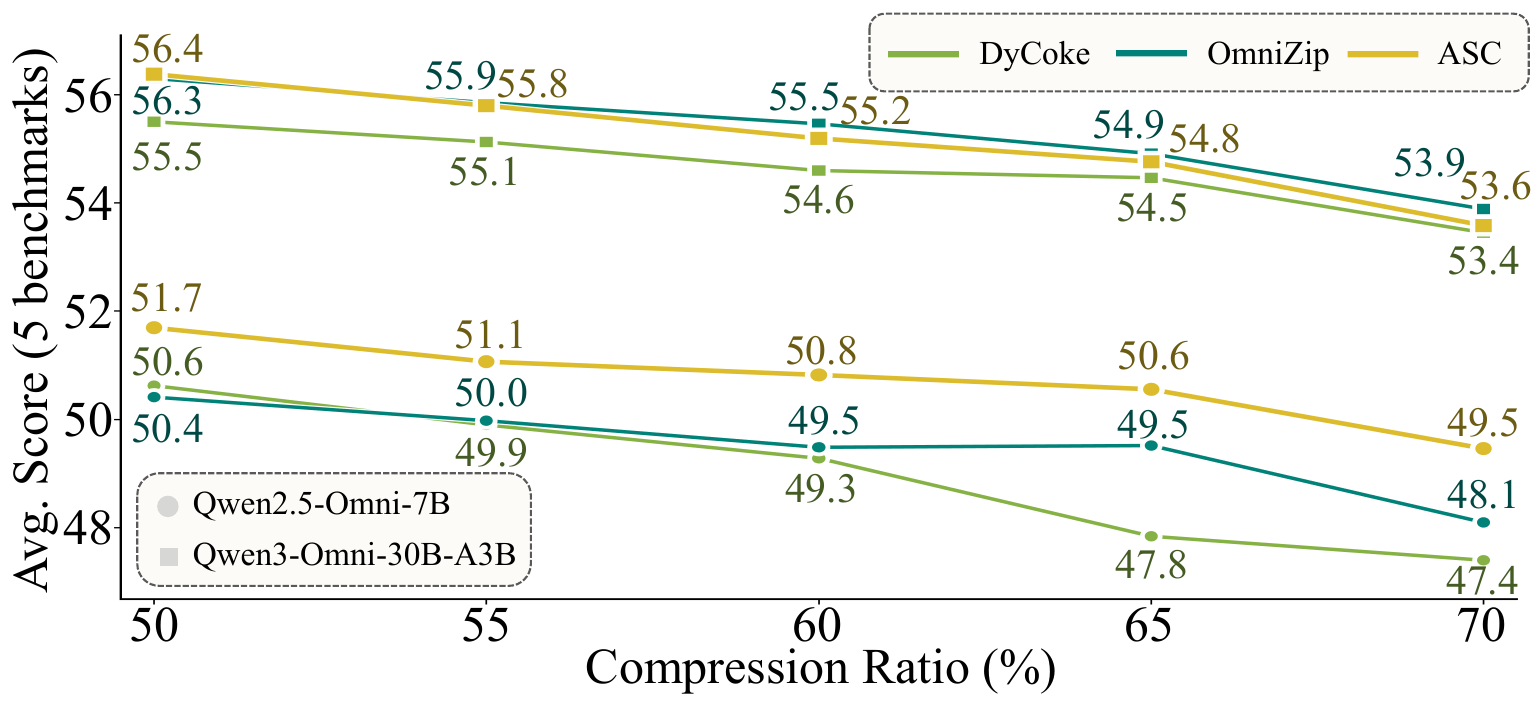}
\hfil
\caption{Accuracy--efficiency trade-off under different compression ratios. It reports the average score over five benchmarks for Qwen2.5-Omni-7B and Qwen3-Omni-30B-A3B.}
\label{fig:ratio_curve}
\end{figure}

\subsection{Accuracy--Efficiency Trade-off}
\label{sec:exp:ratio}

Fig.~\ref{fig:ratio_curve} evaluates whether ASC remains robust beyond the single operating point used in Table~\ref{tab:main}.
We vary the compression ratio, defined as the fraction of removed tokens, from $50\%$ to $70\%$ and report the average score over five benchmarks.
On Qwen2.5-Omni-7B, ASC consistently outperforms DyCoke and OmniZip, retaining $49.5$ at $70\%$ compression versus $47.4$ and $48.1$, respectively.
On Qwen3-Omni-30B-A3B, ASC performs best at $50\%$ compression; OmniZip is slightly higher at several stronger compression ratios, but the differences remain marginal, while ASC consistently outperforms DyCoke.
Overall, ASC offers a stable accuracy--compression trade-off across model scales.

\subsection{Ablation Studies}
\label{sec:exp:ablation}

\begin{figure}[t]
\centering
\includegraphics[width=3.2in]{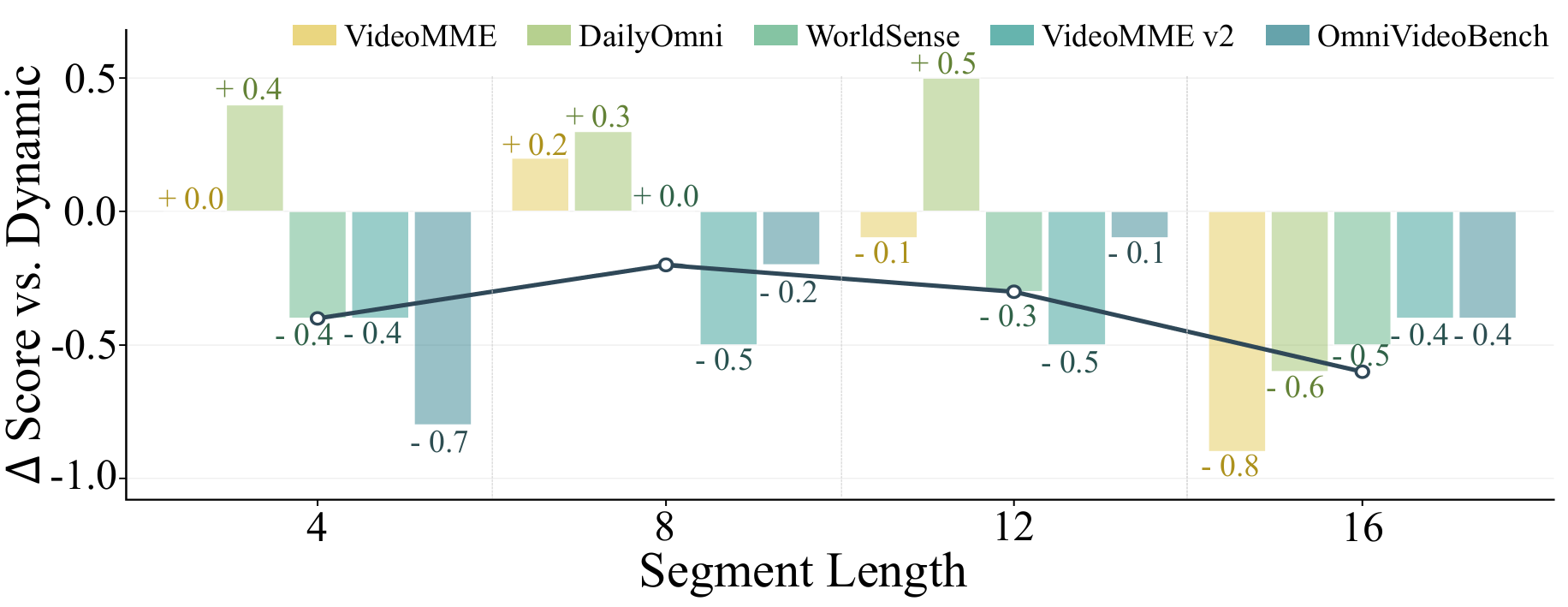}
\hfil
\caption{Effect of segment length under a matched keep ratio. Bars show per-benchmark score changes relative to dynamic segmentation, and the line shows their average.}
\label{fig:segment_length}
\end{figure}

\paragraph{Dynamic segmentation.}
Fig.~\ref{fig:segment_length} isolates the role of dynamic segmentation by comparing ASC with fixed segment lengths of $4$, $8$, $12$, and $16$ frames, spanning the range supported by ASC-ViT, under the same keep ratio.
Dynamic segmentation achieves the best average performance, whereas no fixed length is consistently optimal across benchmarks.
Length $8$ is the strongest fixed alternative, while length $16$ degrades all five benchmarks, indicating that overly long segments can group unrelated events.
These results support using audio-visual saliency to adapt segment boundaries to the content rather than imposing a fixed temporal window.

\begin{table}[t]
\centering
\small
\setlength{\tabcolsep}{4pt}
\begin{tabular}{l ccccc}
\toprule
Configuration & VME & VMEv2 & DailyOmni & WS & OVBench \\
\midrule
Full Tokens           & \textbf{68.3} & 27.0 & \textbf{63.5} & 45.8 & 33.7 \\
ASC        & \textbf{68.3} & \textbf{27.3} & 60.5 & \textbf{46.4} & \textbf{35.8} \\
\bottomrule
\end{tabular}
\caption{Performance before language-model SFT on Qwen2.5-Omni-7B. Both Full Tokens and ASC are evaluated without LLM adaptation.}
\label{tab:uptrain}
\end{table}

\paragraph{Effect of LLM adaptation.}
Table~\ref{tab:uptrain} evaluates ASC before language-model SFT.
Without LLM adaptation, ASC matches or improves Full Tokens on four of the five benchmarks, showing that the compressed representation already preserves most task-relevant information.
The main exception is DailyOmni, where performance drops from $63.5$ to $60.5$, with the degradation concentrated in the AV Event Alignment and Event Sequence categories.
This observation motivates including temporal-alignment data during adaptation, as the altered token layout and discontinuous positions can disrupt fine-grained audio-visual synchronization.
After only $400$ SFT steps, with LongVALE providing explicit supervision for audio-visual temporal alignment, ASC recovers both categories to the same performance as the uncompressed Full Tokens model adapted with the same data and training schedule.
This controlled recovery indicates that compression does not irreversibly remove the temporal evidence required by these tasks. Instead, the initial degradation primarily reflects the language model's mismatch with the compressed token organization.
The final ASC model reaches $65.8$ on DailyOmni (Table~\ref{tab:main}).

\begin{table}[t]
\centering
\small
\setlength{\tabcolsep}{6pt}
\begin{tabular}{l cc}
\toprule
Variant & VideoMME & DailyOmni \\
\midrule
\textbf{ASC (full)}                       & 70.6 & 65.8 \\
\midrule
Original ViT (unadapted)                  & 63.3 & 56.8 \\
w/o merger/LLM adaptation                 & 67.2 & 59.2 \\
w/o ITP (use EVS)                         & 69.9 & 65.4 \\
Per-frame independent encoding            & 69.7 & 64.4 \\
w/o cross-modal binding ($w{=}0$)         & 70.4 & 65.3 \\
\bottomrule
\end{tabular}
\caption{Component and adaptation ablations on Qwen2.5-Omni-7B. All variants retain the remaining ASC pipeline.}
\label{tab:ablation}
\end{table}

\paragraph{Component analysis.}
Table~\ref{tab:ablation} examines how each design improves the fidelity of ASC under compression.
Directly applying cross-frame pruning and joint encoding to the original ViT, without distillation or frame embeddings, yields $63.3$ on VideoMME and $56.8$ on DailyOmni.
Distilling ASC-ViT improves these scores to $67.2$ and $59.2$, even without merger or LLM adaptation, confirming that ViT adaptation improves the modeling of sparse cross-frame inputs.
However, comparison with ASC before LLM SFT in Table~\ref{tab:uptrain} isolates a further benefit from merger adaptation: tuning the merger raises the scores to $68.3$ and $60.5$, gains of $1.1$ and $1.3$ points.
This shows that ViT distillation alone cannot fully eliminate the distribution shift in compressed visual tokens.
End-to-end supervision of the lightweight merger bridges this residual mismatch while updating only a small number of parameters, making the additional adaptation inexpensive.

To evaluate patch selection, we replace ITP with the EVS selection mechanism in ASC.
The complete ASC improves over this variant by $0.7$ points on VideoMME and $0.4$ points on DailyOmni.
Since EVS selects patches from their differences with the immediately preceding frame, the improvement shows that integrating temporal changes before triggering retention produces more informative patch selections.

Compared with independent frame encoding, segment-wide joint encoding improves VideoMME by $0.9$ points and DailyOmni by $1.4$ points.
By concatenating all retained patches before bidirectional ViT attention, it preserves full-context modeling under pruning, allowing every retained token to attend to the entire segment.

Finally, incorporating Cross-Modal Anchor Binding improves VideoMME by $0.2$ points and DailyOmni by $0.5$ points over visual-only boundary detection.
The larger improvement on DailyOmni demonstrates that audio saliency provides complementary evidence for more accurate video segment boundaries in audio-visual content.
Together, these results show that ASC progressively improves the fidelity of pre-ViT compression through adapted cross-frame modeling, temporally integrated patch selection, joint segment representation, and audio-informed boundary detection.

\section{Conclusion}

We introduced Anchor-Segment Consolidation (ASC), a unified multimodal token compression framework for efficient long-video understanding with Omni models.
Its central innovation, ASC-ViT, removes redundant patches before they enter any ViT layer, converting token reduction into direct encoder savings rather than merely shortening the sequence processed by the language model.
Integrate-and-Trigger Pruning accumulates temporal evidence to retain informative patches, while segment-wide bidirectional attention jointly models the retained patches to preserve full-context interactions under sparsity.
ASC further couples audio and visual saliency to determine video segment boundaries while consolidating audio tokens around independently selected anchors.
Across five benchmarks, ASC reduces ViT latency by 55\% and achieves a 2.17$\times$ speedup without degrading average performance, establishing pre-encoding multimodal compression as a practical and accelerator-compatible direction for long-video Omni models.

\section*{Acknowledgments}
This work was supported by the National Natural Science Foundation of China (62506194 and 62495064).

\bibliography{aaai2027}

@book{gerstner2002spiking,
  title     = {Spiking Neuron Models: Single Neurons, Populations, Plasticity},
  author    = {Gerstner, Wulfram and Kistler, Werner M.},
  year      = {2002},
  publisher = {Cambridge University Press}
}

@misc{castellano2018pyscenedetect,
  title        = {{PySceneDetect}: Intelligent scene cut detection and video splitting tool},
  author       = {Castellano, Brandon},
  year         = {2018},
  howpublished = {\url{https://www.scenedetect.com}}
}

@inproceedings{lienhart1999shot,
  title     = {Comparison of Automatic Shot Boundary Detection Algorithms},
  author    = {Lienhart, Rainer},
  booktitle = {Storage and Retrieval for Image and Video Databases VII, Proceedings of SPIE},
  volume    = {3656},
  pages     = {290--301},
  year      = {1999}
}

@article{zacks2007event,
  title   = {Event perception: A mind/brain perspective},
  author  = {Zacks, Jeffrey M. and Speer, Nicole K. and Swallow, Khena M. and Braver, Todd S. and Reynolds, Jeremy R.},
  journal = {Psychological Bulletin},
  volume  = {133},
  number  = {2},
  pages   = {273--293},
  year    = {2007},
  publisher = {American Psychological Association}
}

@article{kurby2008segmentation,
  title   = {Segmentation in the perception and memory of events},
  author  = {Kurby, Christopher A. and Zacks, Jeffrey M.},
  journal = {Trends in Cognitive Sciences},
  volume  = {12},
  number  = {2},
  pages   = {72--79},
  year    = {2008},
  publisher = {Elsevier}
}

@article{squire2015memory,
  title   = {Memory consolidation},
  author  = {Squire, Larry R. and Genzel, Lisa and Wixted, John T. and Morris, Richard G.},
  journal = {Cold Spring Harbor Perspectives in Biology},
  volume  = {7},
  number  = {8},
  pages   = {a021766},
  year    = {2015},
  publisher = {Cold Spring Harbor Laboratory Press}
}

@misc{su2021roformer,
  title   = {RoFormer: Enhanced Transformer with Rotary Position Embedding},
  author  = {Su, Jianlin and Lu, Yu and Pan, Shengfeng and Murtadha, Ahmed and Wen, Bo and Liu, Yunfeng},
  note = {arXiv preprint arXiv:2104.09864},
  year    = {2021}
}

@inproceedings{dao2022flashattention,
  title     = {{FlashAttention}: Fast and Memory-Efficient Exact Attention with IO-Awareness},
  author    = {Dao, Tri and Fu, Daniel Y. and Ermon, Stefano and Rudra, Atri and R{\'e}, Christopher},
  booktitle = {Advances in Neural Information Processing Systems},
  year      = {2022}
}

@inproceedings{dao2023flashattention2,
  title     = {{FlashAttention-2}: Faster Attention with Better Parallelism and Work Partitioning},
  author    = {Dao, Tri},
  booktitle = {International Conference on Learning Representations},
  year      = {2024},
  volume={2024},
  pages={35549--35562},
}

@inproceedings{hinton2015distilling,
  title     = {Distilling the Knowledge in a Neural Network},
  author    = {Hinton, Geoffrey and Vinyals, Oriol and Dean, Jeff},
  booktitle = {NeurIPS Deep Learning and Representation Learning Workshop},
  year      = {2015}
}

@inproceedings{bengio2009curriculum,
  title={Curriculum learning},
  author={Bengio, Yoshua and Louradour, J{\'e}r{\^o}me and Collobert, Ronan and Weston, Jason},
  booktitle = {Proceedings of the 26th annual international conference on machine learning},
  pages={41--48},
  year={2009}
}

@inproceedings{radford2023whisper,
  title     = {Robust Speech Recognition via Large-Scale Weak Supervision},
  author    = {Radford, Alec and Kim, Jong Wook and Xu, Tao and Brockman, Greg and McLeavey, Christine and Sutskever, Ilya},
  booktitle = {International Conference on Machine Learning},
  pages     = {28492--28518},
  year      = {2023}
}

@article{tavanaei2019snn,
  title   = {Deep Learning in Spiking Neural Networks},
  author  = {Tavanaei, Amirhossein and Ghodrati, Masoud and Kheradpisheh, Saeed Reza and Masquelier, Timoth{\'e}e and Maida, Anthony},
  journal = {Neural Networks},
  volume  = {111},
  pages   = {47--63},
  year    = {2019},
  publisher = {Elsevier}
}

@inproceedings{girshick2015fastrcnn,
  title     = {Fast {R-CNN}},
  author    = {Girshick, Ross},
  booktitle = {Proceedings of the IEEE International Conference on Computer Vision},
  pages     = {1440--1448},
  year      = {2015}
}

@inproceedings{choi2024vidtldr,
  title     = {vid-TLDR: Training Free Token Merging for Light-weight Video Transformer},
  author    = {Choi, Joonmyung and Lee, Sanghyeok and Chu, Jaewon and Choi, Minhyuk and Kim, Hyunwoo J.},
  booktitle = {Proceedings of the IEEE/CVF Conference on Computer Vision and Pattern Recognition},
  pages     = {18771--18781},
  year      = {2024}
}

@article{zhang2024longva,
  title   = {Long Context Transfer from Language to Vision},
  author  = {Zhang, Peiyuan and Zhang, Kaichen and Li, Bo and Zeng, Guangtao and Yang, Jingkang and Zhang, Yuanhan and Wang, Ziyue and Tan, Haoran and Li, Chunyuan and Liu, Ziwei},
  journal = {Transactions on Machine Learning Research},
  year    = {2025}
}

@misc{bagrov2025evs,
  title   = {Efficient Video Sampling: Pruning Temporally Redundant Tokens for Faster VLM Inference},
  author  = {Bagrov, Natan and Khvedchenia, Eugene and Tymchenko, Borys and Aharon, Shay and Kadoch, Lior and Keren, Tomer and Masad, Ofri and Geifman, Yonatan and Zilberstein, Ran and Rintamaki, Tuomas and Le, Matthieu and Tao, Andrew},
  note = {arXiv preprint arXiv:2510.14624},
  year    = {2025}
}

@inproceedings{bolya2023tome,
  title     = {Token Merging: Your ViT But Faster},
  author    = {Bolya, Daniel and Fu, Cheng-Yang and Dai, Xiaoliang and Zhang, Peizhao and Feichtenhofer, Christoph and Hoffman, Judy},
  booktitle = {International Conference on Learning Representations},
  year      = {2023}
}

@inproceedings{chen2024fastv,
  title     = {An Image is Worth 1/2 Tokens After Layer 2: Plug-and-Play Inference Acceleration for Large Vision-Language Models},
  author    = {Chen, Liang and Zhao, Haozhe and Liu, Tianyu and Bai, Shuai and Lin, Junyang and Zhou, Chang and Chang, Baobao},
  booktitle = {European Conference on Computer Vision},
  pages     = {19--35},
  year      = {2024}
}

@misc{an2026llavaov2,
  title={Llava-onevision-2: Towards next-generation perceptual intelligence},
  author={An, Xiang and Xie, Yin and Tang, Feilong and Yan, Yunyao and Tan, Huajie and Zhu, Didi and Chen, Changrui and Zhao, Xiuwei and Qin, Bin and Yang, Kaicheng and others},
  note={arXiv preprint arXiv:2605.25979},
  year={2026}
}

@inproceedings{wang2026earlytom,
    title={EarlyTom: Early Token Compression Completes Fast Video Understanding},
    author={Wang, Hesong and Jin, Xin and Lu, Lu and Li, Chenhaowen and Chen, Jian and Liu, Qiang and Wang, Huan},
    booktitle = {Proceedings of the IEEE/CVF Conference on Computer Vision and Pattern Recognition},
    year={2026}
}

@inproceedings{tao2024dycoke,
  title   = {DyCoke: Dynamic Compression of Tokens for Fast Video Large Language Models},
  author  = {Tao, Keda and Qin, Can and You, Haoxuan and Sui, Yang and Wang, Huan},
  booktitle = {Proceedings of the IEEE/CVF Conference on Computer Vision and Pattern Recognition},
  pages   = {18992--19001},
  year={2025}
}

@inproceedings{shang2024prumerge,
  title     = {LLaVA-PruMerge: Adaptive Token Reduction for Efficient Large Multimodal Models},
  author    = {Shang, Yuzhang and Cai, Mu and Xu, Bingxin and Lee, Yong Jae and Yan, Yan},
  booktitle = {Proceedings of the IEEE/CVF International Conference on Computer Vision},
  pages     = {22857--22867},
  year      = {2025}
}

@inproceedings{ye2024vocollama,
  title     = {VoCo-LLaMA: Towards Vision Compression with Large Language Models},
  author    = {Ye, Xubing and Gan, Yukang and Huang, Xiaoke and Ge, Yixiao and Shan, Ying and Tang, Yansong},
  booktitle = {Proceedings of the IEEE/CVF Conference on Computer Vision and Pattern Recognition},
  pages     = {29836--29846},
  year      = {2025}
}

@inproceedings{lin2024videollava,
  title     = {Video-LLaVA: Learning United Visual Representation by Alignment Before Projection},
  author    = {Lin, Bin and Ye, Yang and Zhu, Bin and Cui, Jiaxi and Ning, Munan and Jin, Peng and Yuan, Li},
  booktitle = {Proceedings of the Conference on Empirical Methods in Natural Language Processing},
  pages     = {5971--5984},
  year      = {2024}
}

@misc{xu2024pllava,
  title   = {PLLaVA: Parameter-free LLaVA Extension from Images to Videos for Video Dense Captioning},
  author  = {Xu, Lin and Zhao, Yilin and Zhou, Daquan and Lin, Zhijie and Ng, See Kiong and Feng, Jiashi},
  note = {arXiv preprint arXiv:2404.16994},
  year    = {2024}
}

@inproceedings{tao2025omnizip,
  title   = {OmniZip: Audio-Guided Dynamic Token Compression for Fast Omnimodal Large Language Models},
  author  = {Tao, Keda and Shao, Kele and Yu, Bohan and Wang, Weiqiang and Liu, Jian and Wang, Huan},
  booktitle = {Proceedings of the IEEE/CVF Conference on Computer Vision and Pattern Recognition},
  year    = {2026}
}

@inproceedings{ding2026omnisift,
  title   = {OmniSIFT: Modality-Asymmetric Token Compression for Efficient Omni-modal Large Language Models},
  author  = {Ding, Yue and Ji, Yiyan and Li, Jungang and Liu, Xuyang and Chen, Xinlong and Wu, Junfei and Li, Bozhou and Zeng, Bohan and Shi, Yang and Guan, Yushuo and Zhang, Yuanxing and Liu, Jiaheng and Liu, Qiang and Wan, Pengfei and Wang, Liang},
  booktitle = {International Conference on Machine Learning},
  year    = {2026}
}

@misc{wu2026omarc,
  title   = {O-MARC: Omni Memory-Augmented Compression Distillation for Efficient Video Understanding},
  author  = {Wu, Peiran and Liu, Yunze and Wu, Chi-Hao and Chen, Chen and Shen, Junxiao},
  note = {arXiv preprint arXiv:2605.26584},
  year    = {2026}
}

@misc{deng2026omnirefine,
  title   = {OmniRefine: Alignment-Aware Cooperative Compression for Efficient Omnimodal Large Language Models},
  author  = {Deng, Yuchen and Cai, Zidang and Zheng, Hai-Tao and Wang, Jie and Yang, Feidiao and Han, Yuxing},
  note = {arXiv preprint arXiv:2605.12056},
  year    = {2026}
}

@misc{park2026omnidrop,
  title   = {OmniDrop: Layer-wise Token Pruning for Omni-modal LLMs via Query-Guidance},
  author  = {Park, Yeo Jeong and Jang, Hyemi and Choi, Minseo and Lee, Jongsun and Choi, Jooyoung and Jeon, Yongkweon},
  note = {arXiv preprint arXiv:2605.14458},
  year    = {2026}
}

@misc{xu2025qwen25omni,
  title   = {Qwen2.5-Omni Technical Report},
  author  = {Xu, Jin and Guo, Zhifang and He, Jinzheng and Hu, Hangrui and He, Ting and Bai, Shuai and Chen, Keqin and Wang, Jialin and Fan, Yang and Dang, Kai and Zhang, Bin and Wang, Xiong and Chu, Yunfei and Lin, Junyang},
  note = {arXiv preprint arXiv:2503.20215},
  year    = {2025}
}

@misc{xu2025qwen3omni,
  title={Qwen3-omni technical report},
  author={Xu, Jin and Guo, Zhifang and Hu, Hangrui and Chu, Yunfei and Wang, Xiong and He, Jinzheng and Wang, Yuxuan and Shi, Xian and He, Ting and Zhu, Xinfa and others},
  note={arXiv preprint arXiv:2509.17765},
  year={2025}
}

@article{zhang2024llavavideo,
  title   = {LLaVA-Video: Video Instruction Tuning With Synthetic Data},
  author  = {Zhang, Yuanhan and Wu, Jinming and Li, Wei and Li, Bo and Ma, Zejun and Liu, Ziwei and Li, Chunyuan},
  journal = {Transactions on Machine Learning Research},
  year    = {2025}
}

@inproceedings{geng2025longvale,
  title     = {LongVALE: Vision-Audio-Language-Event Benchmark Towards Time-Aware Omni-Modal Perception of Long Videos},
  author    = {Geng, Tiantian and Zhang, Jinrui and Wang, Qingni and Wang, Teng and Duan, Jinming and Zheng, Feng},
  booktitle = {Proceedings of the IEEE/CVF Conference on Computer Vision and Pattern Recognition},
  pages     = {18959--18969},
  year      = {2025}
}

@misc{cai2026omnivideo100k,
  title   = {OmniVideo-100K: A Dataset for Audio-Visual Reasoning through Structured Scripts and Evidence Chains},
  author  = {Cai, Xinyue and Fu, Chaoyou and Zhang, Yi-Fan and He, Ran and Shan, Caifeng},
  note = {arXiv preprint arXiv:2606.14702},
  year    = {2026}
}

@inproceedings{fu2024videomme,
  title   = {Video-mme: The first-ever comprehensive evaluation benchmark of multi-modal llms in video analysis},
  author  = {Fu, Chaoyou and Dai, Yuhan and Luo, Yongdong and Li, Lei and Ren, Shuhuai and Zhang, Renrui and Wang, Zihan and Zhou, Chenyu and Shen, Yunhang and Zhang, Mengdan and others},
  booktitle = {Proceedings of the IEEE/CVF Conference on Computer Vision and Pattern Recognition},
  pages   = {24108--24118},
  year    = {2025}
}

@misc{fu2026videommev2,
  title   = {Video-MME-v2: Towards the next stage in benchmarks for comprehensive video understanding},
  author  = {Fu, Chaoyou and Yuan, Haozhi and Dong, Yuhao and Zhang, Yi-Fan and Shen, Yunhang and Hu, Xiaoxing and Li, Xueying and Su, Jinsen and Long, Chengwu and Xie, Xiaoyao and others},
  note = {arXiv preprint arXiv:2604.05015},
  year    = {2026}
}

@misc{zhou2025dailyomni,
  title   = {Daily-Omni: Towards Audio-Visual Reasoning with Temporal Alignment across Modalities},
  author  = {Zhou, Ziwei and Wang, Rui and Wu, Zuxuan and Jiang, Yu-Gang},
  note = {arXiv preprint arXiv:2505.17862},
  year    = {2025}
}

@inproceedings{hong2025worldsense,
  title     = {WorldSense: Evaluating Real-world Omnimodal Understanding for Multimodal LLMs},
  author    = {Hong, Jack and Yan, Shilin and Cai, Jiayin and Jiang, Xiaolong and Hu, Yao and Xie, Weidi},
  booktitle = {International Conference on Learning Representations},
  year      = {2026}
}

@inproceedings{li2025omnivideobench,
  title     = {OmniVideoBench: Towards Audio-Visual Understanding Evaluation for Omni MLLMs},
  author    = {Li, Caorui and Chen, Yu and Ji, Yiyan and Xu, Jin and Cui, Zhenyu and Li, Shihao and Zhang, Yuanxing and Wang, Wentao and Song, Zhenghao and Zhang, Dingling and others},
  booktitle = {International Conference on Learning Representations},
  year      = {2026}
}

@misc{chen2023xllm,
  title  = {{X-LLM}: Bootstrapping Advanced Large Language Models by Treating Multi-Modalities as Foreign Languages},
  author = {Chen, Feilong and Han, Minglun and Zhao, Haozhi and Zhang, Qingyang and Shi, Jing and Xu, Shuang and Xu, Bo},
  note   = {arXiv preprint arXiv:2305.04160},
  year   = {2023}
}

@misc{chen2025mindvl,
  title  = {{MindVL}: Towards Efficient and Effective Training of Multimodal Large Language Models on {Ascend NPUs}},
  author = {Chen, Feilong and Liu, Yijiang and Huang, Yi and Wang, Hao and Tian, Miren and Yu, Ya-Qi and Liao, Minghui and Wu, Jihao},
  note   = {arXiv preprint arXiv:2509.11662v1},
  year   = {2025}
}

@inproceedings{ni2024vilas,
  title     = {{ViLaS}: Exploring the Effects of Vision and Language Context in Automatic Speech Recognition},
  author    = {Ni, Ziyi and Han, Minglun and Chen, Feilong and Meng, Linghui and Shi, Jing and Lv, Pin and Xu, Bo},
  booktitle = {2024 IEEE International Conference on Acoustics, Speech and Signal Processing (ICASSP)},
  pages     = {11366--11370},
  year      = {2024}
}

@inproceedings{yang2026genesis,
  title     = {Genesis: Visual Augmentation Primitives for Multimodal Chain-of-Thought Reasoning},
  author    = {Yang, Fan and Chen, Lifeng and Wang, Yipu and Wang, Han and Chen, Feilong and Chen, Zhiyang and Ma, Yidong and Zhao, Chaoyang and Jiang, Hanqi and Chen, Yibo and Tang, Xu and Hu, Yao and Tang, Ming and Jin, Xiaojie and Zheng, Xiaolong and Wang, Jinqiao},
  booktitle = {Proceedings of the 2026 Conference on Empirical Methods in Natural Language Processing},
  address   = {Budapest, Hungary},
  publisher = {Association for Computational Linguistics},
  pages     = {53310--53328},
  doi       = {10.18653/2026.emnlp-main.2347},
  year      = {2026}
}

@misc{yang2026genesispi,
  title  = {{GenesisPi}: Bidirectional Attention and Multi-Teacher Distillation for Embodied Spatial Reasoning},
  author = {Yang, Fan and Wang, Yipu and Wang, Han and Zheng, Shurong and Li, Zhaowen and Ma, Yidong and Shao, Jiang and Wu, Hao and Zhao, Chaoyang and Tang, Ming and Xie, Feng-Long and Tang, Xu and Chen, Feilong and Zheng, Xiaolong and Wang, Jinqiao},
  note   = {arXiv preprint arXiv:2612.05871},
  year   = {2026}
}

@inproceedings{yang2025focus,
  title     = {{FOCUS}: Unified Vision-Language Modeling for Interactive Editing Driven by Referential Segmentation},
  author    = {Yang, Fan and Zhu, Yousong and Li, Xin and Zhan, Yufei and Zhao, Hongyin and Zheng, Shurong and Wang, Yaowei and Tang, Ming and Wang, Jinqiao},
  booktitle = {Advances in Neural Information Processing Systems},
  volume    = {38},
  pages     = {33408--33437},
  doi       = {10.52202/085713-1123},
  year      = {2025}
}

@misc{yang2026tracevision,
  title  = {{TraceVision}: Trajectory-Aware Vision-Language Model for Human-Like Spatial Understanding},
  author = {Yang, Fan and Zheng, Shurong and Zhao, Hongyin and Zhan, Yufei and Li, Xin and Zhu, Yousong and Zhao, Chaoyang and Tang, Ming and Wang, Jinqiao},
  note   = {arXiv preprint arXiv:2602.19768},
  year   = {2026}
}

@article{yang2026seg,
  title   = {{Seg-LLaVA}: Empowering Pixel-Level Understanding with Large Vision Language Model},
  author  = {Yang, Fan and Zhu, Yousong and Zhan, Yufei and Zhao, Hongyin and Li, Xin and Wang, Yaowei and Tang, Ming and Ning, Xin and Wang, Jinqiao},
  journal = {Pattern Recognition},
  volume  = {179},
  pages   = {113560},
  doi     = {10.1016/j.patcog.2026.113560},
  year    = {2026}
}


\end{document}